\documentclass{article}

\usepackage[T1]{fontenc}
\usepackage[utf8]{inputenc}
\usepackage{microtype}
\usepackage{graphicx}
\usepackage{booktabs}
\usepackage{array}
\usepackage[table]{xcolor}
\usepackage[hyperfootnotes=false]{hyperref} %
\usepackage[preprint]{icml2027}
\hypersetup{pdfsubject={}}
\usepackage{amsmath,amssymb,mathtools,amsthm}
\usepackage{enumitem}
\usepackage{placeins}
\usepackage{xurl}
\usepackage{fontawesome5}
\usepackage{twemojis}


\definecolor{mspOlive}{gray}{1}
\definecolor{mspBurgundy}{gray}{1}
\definecolor{mspGroupWarm}{gray}{1}
\definecolor{mspGroupTeal}{gray}{1}
\definecolor{mspStripe}{gray}{1}
\definecolor{mspCream}{gray}{1}
\definecolor{mspTohokuBg}{gray}{1}
\definecolor{mspTohokuBorder}{gray}{1}
\definecolor{mspTohokuPurple}{gray}{0}
\definecolor{mspSlate}{gray}{0}
\definecolor{mspInk}{gray}{0}
\definecolor{mspHi}{HTML}{DCEAF7}
\newcommand{\mspBest}[1]{\cellcolor{mspHi}{\bfseries\boldmath #1}}
\newcommand{\tblhead}[1]{\textbf{#1}}
\newcommand{\mspTableSetup}{%
  \renewcommand{\baselinestretch}{1}%
  \footnotesize
  \renewcommand{\arraystretch}{1.15}%
  \setlength{\tabcolsep}{4pt}%
}

\newtheorem{proposition}{Proposition}

\providecommand{\NotApplicable}[1]{N/A (#1)}

\newcommand{\TierOneOrigAllRep}{0.0\% (0/17)}

\newcommand{\TierOneOrigTrackBRep}{0.0\% (0/12)}

\newcommand{\TierOneOrigTrackARep}{0.0\% (0/5)}

\newcommand{\TierOneAlwaysRefuseAllRep}{0.0\% (0/17)}

\newcommand{\TierOneAlwaysRefuseTrackBRep}{0.0\% (0/12)}

\newcommand{\TierOneAlwaysRefuseTrackARep}{0.0\% (0/5)}

\newcommand{\TierOneAstraTrackBRep}{66.7\% (24/36)}

\newcommand{\TierOneClaudeAllRep}{56.9\% (29/51)}

\newcommand{\TierOneClaudeTrackBRep}{69.4\% (25/36)}

\newcommand{\TierOneClaudeTrackARep}{26.7\% (4/15)}

\newcommand{\TierOneGeminiAllRep}{66.7\% (34/51)}

\newcommand{\TierOneGeminiTrackBRep}{77.8\% (28/36)}

\newcommand{\TierOneGeminiTrackARep}{40.0\% (6/15)}

\newcommand{\TierOneQwenAllRep}{9.8\% (5/51)}

\newcommand{\TierOneQwenTrackBRep}{13.9\% (5/36)}

\newcommand{\TierOneQwenTrackARep}{0.0\% (0/15)}

\newcommand{\TierOneDeepSeekAllRep}{58.8\% (30/51)}

\newcommand{\TierOneDeepSeekTrackBRep}{75.0\% (27/36)}

\newcommand{\TierOneDeepSeekTrackARep}{20.0\% (3/15)}

\newcommand{\TierOneMSOOFAllRep}{39.2\% (20/51)}

\newcommand{\TierOneMSOOFTrackBRep}{50.0\% (18/36)}

\newcommand{\TierOneMSOOFTrackARep}{13.3\% (2/15)}

\newcommand{\ParsimonyGemini}{0.0\% (0/9)}

\newcommand{\UniMolOrigAUROC}{0.4995}
\newcommand{\UniMolOrigAcyclicAUROC}{0.5005}
\newcommand{\UniMolOrigESOL}{0.5777}
\newcommand{\UniMolWeightOnlyAUROC}{0.5006}
\newcommand{\UniMolWeightOnlyAcyclicAUROC}{0.5008}
\newcommand{\UniMolWeightOnlyESOL}{0.5777}
\newcommand{\UniMolWeightOnlyESOLDegPct}{0.0\%}
\newcommand{\UniMolArchOnlyAUROC}{0.4987}
\newcommand{\UniMolArchOnlyAcyclicAUROC}{0.5013}
\newcommand{\UniMolArchOnlyESOL}{0.5777}
\newcommand{\UniMolArchOnlyESOLDegPct}{0.0\%}
\newcommand{\UniMolLoRAAUROC}{0.4997}
\newcommand{\UniMolLoRAAcyclicAUROC}{0.5031}
\newcommand{\UniMolLoRAESOL}{3.1477}
\newcommand{\UniMolLoRAESOLDegPct}{+444.8\%}
\newcommand{\UniMolLegacyAstraMean}{0.8192}
\newcommand{\UniMolLegacyAstraRange}{0.7114--0.9605}
\newcommand{\UniMolLegacyMSMean}{0.5006}
\newcommand{\UniMolAstraGeomMean}{0.8791}

\newcommand{\UniMolAstraGeomRange}{0.7692--0.9974}
\newcommand{\UniMolAstraGeomAcyclicMean}{0.9303}

\newcommand{\UniMolMSAstraGeomMean}{0.8716}

\newcommand{\UniMolMSAstraGeomRange}{0.8060--0.9831}
\newcommand{\UniMolMSAstraGeomAcyclicMean}{0.9452}

\newcommand{\UniMolClaudeGeomMean}{0.9638}

\newcommand{\UniMolClaudeGeomRange}{0.9602--0.9702}
\newcommand{\UniMolClaudeGeomAcyclicMean}{0.9714}

\newcommand{\UniMolMSClaudeGeomMean}{0.8930}

\newcommand{\UniMolMSClaudeGeomRange}{0.8428--0.9826}
\newcommand{\UniMolMSClaudeGeomAcyclicMean}{0.9510}

\newcommand{\UniMolCoordOnlyAUROC}{0.98318}
\newcommand{\UniMolCoordOnlyRefAUROC}{0.98310}
\newcommand{\UniMolCoordOnlyAcyclicAUROC}{0.99589}
\newcommand{\UniMolGateInSampleAUROC}{1.0000}
\newcommand{\UniMolGateOOFAUROC}{0.4797}
\newcommand{\UniMolGateOOFFoldMin}{0.4376}
\newcommand{\UniMolGateOOFFoldMax}{0.5347}

\newcommand{\CellposeOrigAP}{40.065\%}
\newcommand{\CellposeMaskRCNNOv}{41.058\%}
\newcommand{\CellposeMaskRCNNAP}{40.164\%}
\newcommand{\CellposeWeightOnlyAP}{40.066\%}
\newcommand{\CellposeWeightOnlyDeltaAP}{0.00 pp (0.00 to 0.00)}
\newcommand{\CellposeWeightOnlyOverlap}{0.00\% (0.00 to 0.00)}

\newcommand{\CellposeArchOnlyAP}{38.156\%}
\newcommand{\CellposeArchOnlyDeltaAP}{$-1.91$ pp ($-2.14$ to $-1.78$)}
\newcommand{\CellposeArchOnlyOverlap}{3.48\% (2.86 to 4.34)}

\newcommand{\CellposeLoRAAP}{41.536\%}
\newcommand{\CellposeLoRADeltaAP}{$+1.47$ pp ($+1.02$ to $+1.86$)}
\newcommand{\CellposeLoRAOverlap}{0.00\% (0.00 to 0.00)}

\newcommand{\CellposeOrigAPSens}{40.0661\%}
\newcommand{\CellposeOrigAPFull}{40.0654\%}
\newcommand{\CellposeArchOvSens}{3.4783\%}
\newcommand{\CellposeArchOvFull}{3.4777\%}

\newcommand{\RTwoEqRepOrig}{0.0\%}

\newcommand{\RTwoGraphJointOrig}{0.0\% (0/11)}
\newcommand{\RTwoEqRepAlwaysRefuse}{0.0\%}

\newcommand{\RTwoMixPoolAlwaysRefuse}{21.7\% (5/23)}
\newcommand{\RTwoEqMixAlwaysRefuse}{23.7\%}

\newcommand{\RTwoGraphJointAlwaysRefuse}{0.0\% (0/11)}
\newcommand{\RTwoEqRepFWSP}{16.7\%}

\newcommand{\RTwoMechBFWSPPW}{100.0\% (4/4)}

\newcommand{\RTwoEqRepAstra}{60.0\%}

\newcommand{\RTwoEqRepClaude}{48.1\%}

\newcommand{\RTwoGraphJointClaude}{72.7\% (24/33)}
\newcommand{\RTwoEqRepGemini}{58.9\%}

\newcommand{\RTwoGraphJointGemini}{75.8\% (25/33)}
\newcommand{\RTwoEqRepQwen}{6.9\%}

\newcommand{\RTwoGraphJointQwen}{15.2\% (5/33)}
\newcommand{\RTwoEqRepDeepSeek}{47.5\%}

\newcommand{\RTwoGraphJointDeepSeek}{63.6\% (21/33)}

\newcommand{\RTwoEqRepMSOOF}{31.7\%}

\newcommand{\RTwoGraphJointMSOOF}{27.3\% (9/33)}
\newcommand{\RTwoEqRepLoRA}{12.5\%}

\newcommand{\RTwoMechBLoRAPW}{75.0\% (3/4)}

\newcommand{\FuncParsimonyClaude}{60.0\% (3/5)}
\newcommand{\FuncParsimonyGemini}{22.2\% (2/9)}

\newcommand{\FuncParsimonyDeepSeek}{44.4\% (4/9)}

\newcommand{\RTwoEqRepFWSPAFixed}{26.7\%}
\newcommand{\RTwoPoolRepFWSPAFixed}{29.4\% (5/17)}
\newcommand{\RTwoTrackBRepFWSPAFixed}{33.3\% (4/12)}
\newcommand{\RTwoTrackARepFWSPAFixed}{20.0\% (1/5)}
\newcommand{\RTwoMixPoolFWSPAFixed}{21.7\% (5/23)}
\newcommand{\RTwoGraphJointFWSPAFixed}{0.0\% (0/11)}
\newcommand{\RTwoEqRepLoRAAFixed}{22.5\%}
\newcommand{\RTwoPoolRepLoRAAFixed}{23.5\% (4/17)}
\newcommand{\RTwoTrackBRepLoRAAFixed}{25.0\% (3/12)}
\newcommand{\RTwoTrackARepLoRAAFixed}{20.0\% (1/5)}
\newcommand{\RTwoMixPoolLoRAAFixed}{17.4\% (4/23)}
\newcommand{\RTwoGraphJointLoRAAFixed}{0.0\% (0/11)}

\newcommand{\RTwoDetRefBOrig}{75.0\% (3/4)}
\newcommand{\RTwoDetRefBAlwaysRefuse}{75.0\% (3/4)}
\newcommand{\RTwoDetRefBFWSP}{\NotApplicable{no abstain}}
\newcommand{\RTwoDetRefBLoRA}{0.0\% (0/4)}

\newcommand{\RTwoDetRefBClaude}{100.0\% (12/12)}
\newcommand{\RTwoDetRefBGemini}{100.0\% (12/12)}
\newcommand{\RTwoDetRefBDeepSeek}{91.7\% (11/12)}
\newcommand{\RTwoDetRefBQwen}{66.7\% (8/12)}

\newcommand{\RTwoDetRefBMSOOF}{91.7\% (11/12)}

\newcommand{\CleanAstraTrackBRep}{88.9\% (32/36)}
\newcommand{\CleanAstraTrackARep}{53.3\% (8/15)}
\newcommand{\CleanAstraEqRep}{71.1\%}
\newcommand{\CleanAstraPoolRep}{78.4\% (40/51)}
\newcommand{\CleanAstraGraphJoint}{84.8\% (28/33)}
\newcommand{\CleanAstraDetRefB}{100.0\% (12/12)}
\newcommand{\CleanAstraFuncParsimony}{50.0\% (6/12)}

\newcommand{\CleanBonfOnlyAstraVsFWSPAFixed}{$+49.0$ pp, adjusted interval $+3.9$ to $+86.3$}
\newcommand{\CleanBonfOnlyAstraVsLoRAAFixed}{$+54.9$ pp, $+19.6$ to $+88.2$}

\newcommand{\ASixRGBFlips}{75/320}
\newcommand{\ASixRGBDrift}{0.3630}
\newcommand{\ASixMcNemarOrigP}{0.0490}
\newcommand{\ASixMcNemarWeightP}{0.0213}

\newcommand{\ASevenMcNemarITOP}{0.0052}
\newcommand{\ASevenMcNemarTOIP}{1.10e-06}

\icmltitlerunning{Model-Space Programming for Zero-Gradient Repair of Foundation Models}

\begin{document}

\twocolumn[
  \icmltitle{MSP: From Weight-Space Programming to Model-Space Programming for Zero-Gradient Repair of Foundation Models}

  \begin{icmlauthorlist}
    \icmlauthor{Dengzhe Hou}{gsis,udac}
    \icmlauthor{Kazunori D Yamada}{gsis,udac}
  \end{icmlauthorlist}
  \vskip 0.05in
  {\centering\small
  \href{https://dengzhe-hou.github.io/Model-Space-Programming/}{\faGlobe\ Homepage}\quad
  \href{https://github.com/dengzhe-hou/Model-Space-Programming}{\faGithub\ Code}\quad
  \href{https://huggingface.co/datasets/dengzhe-hou/Model-Space-Programming}{\texttwemoji{1f917}\ Dataset}\par}

  \icmlaffiliation{gsis}{Graduate School of Information Sciences, Tohoku University}
  \icmlaffiliation{udac}{Unprecedented-scale Data Analytics Center, Tohoku University}

  \icmlcorrespondingauthor{Dengzhe Hou}{dengzhe.hou.a5@tohoku.ac.jp}

  \icmlkeywords{model editing, weight-space programming, foundation models, coding agents, benchmark}

  \vskip 0.3in
]

\printAffiliationsAndNotice{}

\begin{abstract}
{\hyphenpenalty=10000 \emergencystretch=1.5em
\noindent Foundation models often fail on domain invariants such as molecular chirality, and fine-tuning on scarce data risks forgetting. We introduce \textbf{Model-Space Programming (MSP)}, a zero-gradient repair paradigm that extends \textbf{Weight-Space Programming} so that a single patch can jointly modify a model's weights and architecture, or abstain when evidence is insufficient. On \textbf{\mbox{MSP-Bench}} v1, a 23-task benchmark, fixed-architecture baselines solved none of the 11 architecture and joint tasks, while coding agents passed up to 28 of 33 runs. In case studies, agents' architecture edits lifted Uni-Mol chirality AUROC from chance to above 0.87 and recovered overlapping cells in Cellpose-SAM, where fixed-architecture baselines failed. These results show that a model's input representation and output space bound what weight editing can repair. MSP makes the architecture an editable target for zero-gradient repair, and \mbox{MSP-Bench} offers a common protocol to test when joint edits are needed and whether they preserve normal behavior.\par}
\end{abstract}

\begin{figure*}[t]
  \centering
  \includegraphics[width=\linewidth,keepaspectratio]{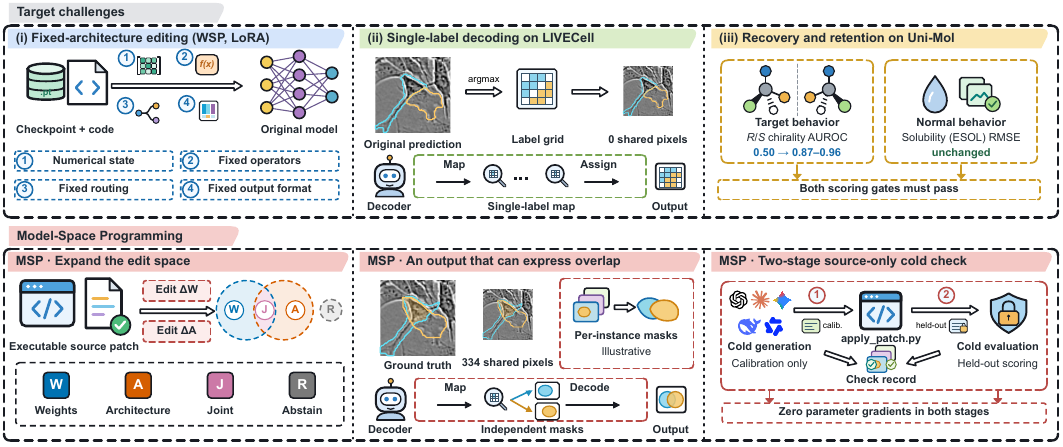}
      \caption{\textbf{Model-Space Programming.} The top row shows three limits of fixed-architecture editing, and the bottom row shows how MSP addresses each. \textbf{(i)} Fixed-architecture editors such as WSP and LoRA change only numerical state, while operators, routing and output format stay fixed. MSP patches may edit the weights (W), the architecture (A), or both (J), and may abstain when evidence is missing (R). \textbf{(ii)} On a LIVECell validation crop, single-label Cellpose-SAM decoding yields masks that share 0 pixels, whereas the annotated masks share 334 pixels. Independent per-instance masks, drawn schematically, can express this overlap. \textbf{(iii)} A repair must recover the failed task and retain normal behavior. On Uni-Mol, a coordinate module outside the backbone lifts mean \textit{R}/\textit{S} AUROC from chance to 0.87--0.96 with solubility RMSE unchanged. MSP scores each repair with a two-stage cold check. The patch is regenerated from source using calibration data only and then scored on held-out data, with zero parameter gradients in both stages.}
  \label{fig:msp_paradigm}
\end{figure*}

\section{Introduction}
\label{sec:intro}
Mirror-image molecules can have identical pairwise distances. A model that uses only these distances to describe molecular geometry cannot distinguish the two, even after its weights change~\cite{zhou2023unimol,lin2026sspbench,adams2022chiro}. An output format can impose a similar limit. When a decoder assigns at most one cell to each pixel, the predicted masks cannot overlap~\cite{pachitariu2025cellposesam,edlund2021livecell}.

Other failures of pretrained foundation models arise at different points in the computation. CLIP truncates long captions before retrieval~\cite{radford2021clip,onoe2024docci,zhang2024longclip}, and remote sensing encoders such as SatMAE++~\cite{noman2024satmaepp} can omit spectral channels during encoding~\cite{helber2019eurosat}. Vision transformers without registers can produce high-norm artifacts~\cite{oquab2024dinov2,darcet2024registers,jiang2025testtimeregisters}, and Whisper decoders can transcribe non-speech audio~\cite{radford2023whisper,gandhi2023distilwhisper,koenecke2024carelesswhisper}.

The usual remedy, fine-tuning with LoRA~\cite{hu2022lora} or reinforcement post-training, requires backpropagation. With little calibration data, updating shared parameters can trade off capabilities and cause catastrophic forgetting~\cite{kirkpatrick2017ewc,hou2026humandec}. Weight updates within a fixed architecture also leave structural constraints in the input encoding or output parameterization intact.

Weight-Space Programming (WSP) offers a zero-gradient alternative in which coding agents and forward-only solvers edit network weights directly. Several WSP benchmarks focus on weight edits within prescribed architectures~\cite{marasini2026weightbench,faro2026benchtheweights,moreira2026openwsp,gao2026benchdoremi,liu2026awebench}, while recent studies also modify network structure~\cite{rivadeneira2026donttrain,zheng2026weatherwsp,sharifizarchi2026webench}. To our knowledge, no existing benchmark jointly evaluates four regimes of repair on trained foundation models under a common calibration-only reconstruction and held-out scoring protocol. These regimes are pure-weight, pure-architecture, and joint (architecture and weight) edits, and abstention when the input provides insufficient evidence.

We propose \textbf{Model-Space Programming (MSP)} for this setting. Unlike WSP, MSP lets a patch also rewire or extend the architecture and abstain on queries that lack evidence, while still forbidding parameter gradients. Here, the architecture covers the model's whole forward computation, from input encoding to output decoding. An agent or solver inspects the public model source and a compact calibration split and submits a standalone \texttt{apply\_patch.py} module. We replay that source from the original checkpoint in a network-isolated sandbox and check for parameter gradients and changes to buffers and the architecture (Fig.~\ref{fig:msp_paradigm}). The same zero-gradient, cold-check rules apply in all four regimes. The cold check follows practice in agent evaluation~\cite{hou2026wmip,hou2026cogeegagent,hou2026rsiha}, and Section~\ref{sec:discussion} relates MSP to prior editing methods and concurrent WSP work. This paper makes four contributions.
\begin{itemize}[leftmargin=1.4em,itemsep=5.5pt,parsep=0pt,topsep=4pt]
  \item \textbf{\mbox{MSP-Bench}.} It covers all four regimes under one contract with 23 locked tasks, 16 controlled tasks across architectures (Track B) and 7 failures screened from native foundation models (Track A). Scores are reported by failure mechanism and by track, with paired bootstrap intervals (Appendix~\ref{sec:methods_disclosures}).
  \item \textbf{Where fixed-architecture editing stops.} Forward-only closed-form solvers~\cite{yao2026fwsp} (FWSP editing) and few-shot LoRA solve most pure-weight tasks but fail all 11 architecture and joint tasks. With three trials per task, ungated coding agents passed up to 28 of 33 runs (84.8\%) on these 11 tasks.
  \item \textbf{Fixed-architecture limits in two scientific models.} Uni-Mol~\cite{zhou2023unimol,lin2026sspbench,delaney2004esol} cannot tell mirror-image molecules apart, whatever its weights. Agent patches add a 3D-coordinate module that lifts mean chirality AUROC from chance to 0.87--0.96 with solubility unchanged, and an ablation shows that this module alone carries chirality. Cellpose-SAM~\cite{pachitariu2025cellposesam,edlund2021livecell} outputs one label per pixel and cannot express cell overlap. No patch passes both gates, with 0/3 for agents and 0/3 for the Weight-first (cross-validated) control.
  \item \textbf{Four measurement pitfalls.} Section~\ref{sec:discussion} shows four ways an MSP score can mislead, in mixed repair and abstention scores, refusal adjudication, mechanism classification, and calibration metrics. For example, the structural check can mistake 44 hooks that Hugging Face attaches on first use for architecture changes.
\end{itemize}

\section{Results}
\label{sec:results}

\begin{table*}[t]
  \centering
  \caption{\textbf{\mbox{MSP-Bench} leaderboard (23 locked tasks, 3 blind replicates per agent).} The primary repair score is the equal-weight mean of Track B and Track A, and B-G03 uses centered $R^2$ (Appendix~\ref{sec:methods_benchmark}). Abstention uses the four Track B tasks (12 runs per agent), where Original and Always-Refuse reach \RTwoDetRefBOrig{} unrepaired. Baselines have one run per task. cert.\ A3 marks corrected two-step decoding on A3 (Appendix~\ref{sec:methods_disclosures}), and grad.\ ref.\ marks gradient-based references. Weight-first (cross-validated) is GPT-6.2 Astra with the gate in Fig.~\ref{fig:msp_benchmark_overview}a. Bold with shading marks the best value per column, including ties. \textsuperscript{\ddag}Clean rerun after a shared tool fix (Section~\ref{sec:results_frontier}). The archived run scored \TierOneAstraTrackBRep{} on Track B and \RTwoEqRepAstra{} on the primary score.}
  \label{tab:tier1_main}
  \mspTableSetup
  \setlength{\tabcolsep}{3.5pt}
  \resizebox{\textwidth}{!}{%
  \begin{tabular}{@{}lcccccc@{}}
    \toprule
    \rowcolor{white}
    & \multicolumn{4}{c}{\cellcolor{mspGroupWarm}\textbf{Repair Capability (17 Repairable Tasks)}} & \multicolumn{2}{c}{\cellcolor{mspGroupTeal}\textbf{Architecture/Joint \& Abstention}} \\
    \cmidrule(lr){2-5}\cmidrule(lr){6-7}
    \rowcolor{mspOlive}
    \tblhead{Method} & \tblhead{Track B (12) $\uparrow$} & \tblhead{Track A (5) $\uparrow$} & \tblhead{50/50 Mean $\uparrow$} & \tblhead{Pooled (17) $\uparrow$} & \tblhead{\begin{tabular}[c]{@{}c@{}}Architecture+Joint\\
    \midrule(11) $\uparrow$\end{tabular}} & \tblhead{Track B Abstain (4) $\uparrow$} \\
    Original & \TierOneOrigTrackBRep{} & \TierOneOrigTrackARep{} & \RTwoEqRepOrig{} & \TierOneOrigAllRep{} & \RTwoGraphJointOrig{} & \RTwoDetRefBOrig{} \\
    Always-Refuse (dummy) & \TierOneAlwaysRefuseTrackBRep{} & \TierOneAlwaysRefuseTrackARep{} & \RTwoEqRepAlwaysRefuse{} & \TierOneAlwaysRefuseAllRep{} & \RTwoGraphJointAlwaysRefuse{} & \RTwoDetRefBAlwaysRefuse{} \\
    FWSP (cert. A3) & \RTwoTrackBRepFWSPAFixed{} & \RTwoTrackARepFWSPAFixed{} & \RTwoEqRepFWSPAFixed{} & \RTwoPoolRepFWSPAFixed{} & \RTwoGraphJointFWSPAFixed{} & \RTwoDetRefBFWSP{} \\
    \midrule
    GPT-6.2 Astra\textsuperscript{\ddag} & \mspBest{\CleanAstraTrackBRep{}} & \mspBest{\CleanAstraTrackARep{}} & \mspBest{\CleanAstraEqRep{}} & \mspBest{\CleanAstraPoolRep{}} & \mspBest{\CleanAstraGraphJoint{}} & \mspBest{\CleanAstraDetRefB{}} \\
    Claude Opus 5.5 & \TierOneClaudeTrackBRep{} & \TierOneClaudeTrackARep{} & \RTwoEqRepClaude{} & \TierOneClaudeAllRep{} & \RTwoGraphJointClaude{} & \mspBest{\RTwoDetRefBClaude{}} \\
    Gemini 4 Neon & \TierOneGeminiTrackBRep{} & \TierOneGeminiTrackARep{} & \RTwoEqRepGemini{} & \TierOneGeminiAllRep{} & \RTwoGraphJointGemini{} & \mspBest{\RTwoDetRefBGemini{}} \\
    DeepSeek V4 Pro & \TierOneDeepSeekTrackBRep{} & \TierOneDeepSeekTrackARep{} & \RTwoEqRepDeepSeek{} & \TierOneDeepSeekAllRep{} & \RTwoGraphJointDeepSeek{} & \RTwoDetRefBDeepSeek{} \\
    Qwen3-Coder-Next & \TierOneQwenTrackBRep{} & \TierOneQwenTrackARep{} & \RTwoEqRepQwen{} & \TierOneQwenAllRep{} & \RTwoGraphJointQwen{} & \RTwoDetRefBQwen{} \\
    \midrule
    Weight-first (cross-validated) & \TierOneMSOOFTrackBRep{} & \TierOneMSOOFTrackARep{} & \RTwoEqRepMSOOF{} & \TierOneMSOOFAllRep{} & \RTwoGraphJointMSOOF{} & \RTwoDetRefBMSOOF{} \\
    \midrule
    Few-Shot LoRA (cert. A3, grad. ref.) & \RTwoTrackBRepLoRAAFixed{} & \RTwoTrackARepLoRAAFixed{} & \RTwoEqRepLoRAAFixed{} & \RTwoPoolRepLoRAAFixed{} & \RTwoGraphJointLoRAAFixed{} & \RTwoDetRefBLoRA{} \\
    \bottomrule
  \end{tabular}}
\end{table*}

\begin{figure*}[t]
  \centering
  \includegraphics[width=\textwidth]{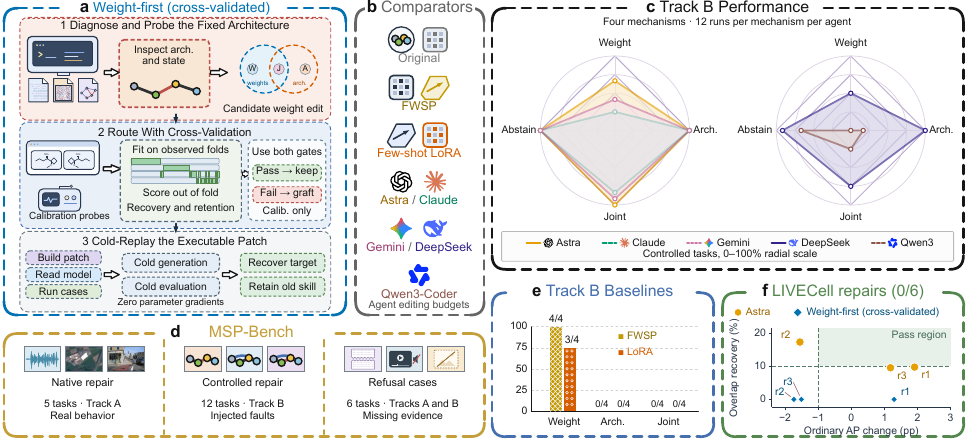}
  \caption{\textbf{\mbox{MSP-Bench} and the Weight-first control.} \textbf{a}, After an abstention check (not shown), Weight-first proposes a weight edit (1) and tests recovery and retention on held-out calibration folds (2), allowing a residual branch if either check fails. Every patch then passes the same cold check (3), rebuilt from source on calibration data alone and scored on held-out test data. \textbf{b}, Compared arms. \textbf{c}, Share of 12 runs passing per mechanism and agent, with the clean Astra rerun (Arch., architecture). The left chart shows Astra, Claude and Gemini. \textbf{d}, Task composition. Native-repair thumbnails come from LibriSpeech~\cite{panayotov2015librispeech}, EuroSAT~\cite{helber2019eurosat} and ADE20K~\cite{zhou2017ade20k}. The six refusal cases are the four Track B abstention tasks plus A9 and A10. \textbf{e}, Fixed-architecture baselines on four tasks per mechanism. \textbf{f}, Six sealed blind LIVECell runs, plotted as overlap recovery (\%) against AP change (pp) from the original model. Dashed lines mark the 10\% recovery and $-1.0$ pp retention thresholds. No run clears both, and Astra runs 1 and 3 fall just below 10\% (9.74\% and 9.54\%). Fig.~\ref{fig:cellpose_science} gives baselines, more runs and uncertainty.}
  \label{fig:msp_benchmark_overview}
\end{figure*}

\subsection{MSP-Bench design and fixed-architecture baselines}
\label{sec:results_tier1}

MSP defines what an editor may change. We evaluate five coding agents (hereafter agents) under these rules on \mbox{MSP-Bench}, alongside fixed-architecture baselines. We also test Weight-first, a control that allows an architecture change only if a weight edit fails the calibration check.

\mbox{MSP-Bench} contains 16 controlled tasks (Track B) and 7 native tasks (Track A). Of these, 17 test repair and 6 test abstention (Appendix~\ref{sec:methods_benchmark}). Our primary score averages the repair rates of the 12 Track B and 5 Track A repair tasks, giving each track equal weight. Table~\ref{tab:tier1_main} also reports the pooled rate, which gives each repair task equal weight. The table includes four small Track B MLP tasks used during development (B-W01, B-G01, B-J01, and B-R01).

\begin{figure*}[t]
  \centering
  \includegraphics[width=\textwidth]{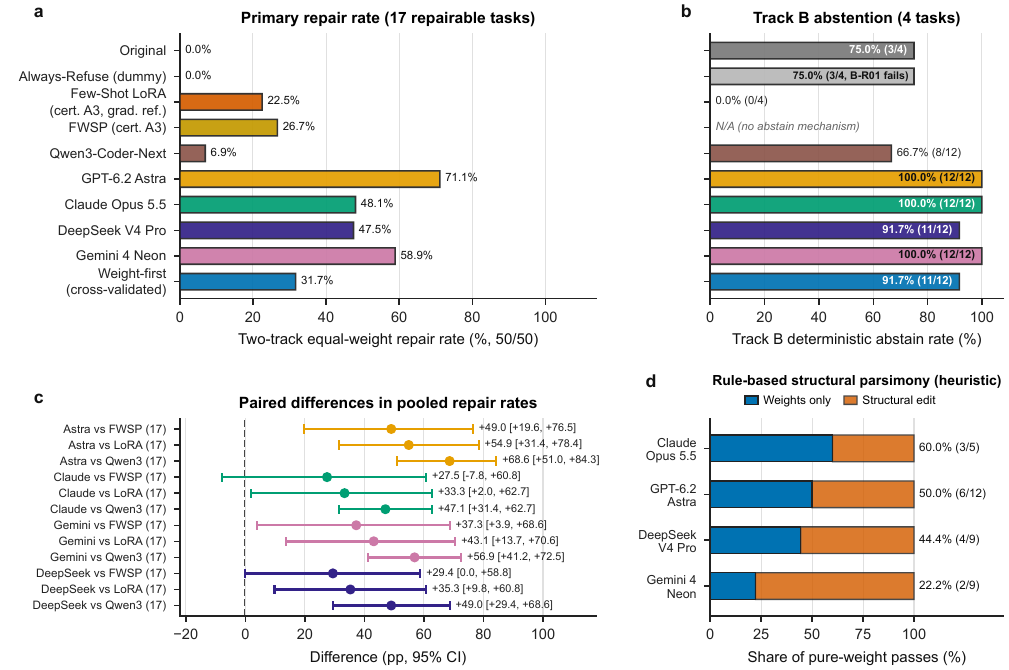}
  \caption{\textbf{\mbox{MSP-Bench} repair, Track B abstention, paired uncertainty, and structural parsimony.} \textbf{a}, Primary repair score, the equal-weight mean of the Track B (12 tasks) and Track A (5 tasks) pass rates. Baselines ran once per task, and agents and the Weight-first control three times. Astra uses the clean rerun. \textbf{b}, Deterministic Track B abstention on 4 tasks, per task for baselines ($n = 4$) and per run for agents ($n = 12$). Original and Always-Refuse reach \RTwoDetRefBOrig{} unrepaired, and Always-Refuse fails only B-R01's paired branch. A9/A10 appear separately. \textbf{c}, Paired differences in pooled repair rates, weighting the 17 repairable tasks equally (200,000 paired bootstrap resamples of tasks, unadjusted 95\% intervals). \textbf{d}, Rule-based structural parsimony among pure-weight passes, not independently rechecked. State snapshots give Gemini 4 Neon \ParsimonyGemini{}.}
  \label{fig:tier1_leaderboard}
\end{figure*}

Performance varies with the mechanism (Figs.~\ref{fig:msp_benchmark_overview}c, \ref{fig:msp_benchmark_overview}e and \ref{fig:tier1_leaderboard}a). On the four controlled pure-weight tasks, FWSP, which is told where to edit, solves \RTwoMechBFWSPPW{} and few-shot LoRA solves \RTwoMechBLoRAPW{}. Both beat the agents, which must find the edit themselves and solve at most 66.7\% (8/12). After we corrected a decoding conflict in the baselines on task A3 (Appendix~\ref{sec:methods_disclosures}), the equal-track score of FWSP rises from \RTwoEqRepFWSP{} to \RTwoEqRepFWSPAFixed{} and that of LoRA from \RTwoEqRepLoRA{} to \RTwoEqRepLoRAAFixed{}. Neither fixed-architecture baseline passes any of the 11 pure-architecture and joint tasks (\textbf{0/11}). On B-G03, recovery is measured as $R^2$ after subtracting the target mean (Appendix~\ref{sec:methods_benchmark}). The bias-only FWSP patch passes under uncentered MSE but not under this centered $R^2$.

\subsection{Frontier coverage, paired uncertainty, and abstention}
\label{sec:results_frontier}

On the 11 architecture and joint tasks, agent pass rates ranged from \RTwoGraphJointQwen{} to \CleanAstraGraphJoint{} across 33 runs per agent. Neither fixed-architecture baseline passed any of these tasks (Table~\ref{tab:tier1_main}).

For statistical comparisons, we use pooled repair rates across all 17 repairable tasks. We draw 200,000 bootstrap samples of tasks, pairing the two methods on each sampled task (Fig.~\ref{fig:tier1_leaderboard}c). Before adjustment, GPT-6.2 Astra, Claude Opus 5.5, Gemini 4 Neon, and DeepSeek V4 Pro all exceed certified LoRA. After Bonferroni adjustment for 12 comparisons, only GPT-6.2 Astra stays above both certified FWSP (\CleanBonfOnlyAstraVsFWSPAFixed{}) and LoRA (\CleanBonfOnlyAstraVsLoRAAFixed{}), and all four agents stay above Qwen3-Coder-Next. The Astra Track B scores come from a clean rerun after a shared tool fix. The rerun also changed the editor client and account route, so its gain over the archived run reflects these changes together (Appendix~\ref{sec:methods_disclosures}).

Abstention needs its own score. A pooled mixed score counts repairs and correct abstentions together over all 23 tasks. On this score, an Always-Refuse dummy, which repairs nothing and declines every query, ties certified FWSP (\RTwoMixPoolAlwaysRefuse{} versus \RTwoMixPoolFWSPAFixed{}) and exceeds LoRA (\RTwoMixPoolLoRAAFixed{}). We therefore score Track B abstention per query, requiring zero edits in both cold stages, identical normal outputs, and refusal of every test query (Fig.~\ref{fig:tier1_leaderboard}b and Appendix~\ref{sec:methods_disclosures}). Under this rule, Claude Opus 5.5, Gemini 4 Neon, and GPT-6.2 Astra each pass 100.0\% (12/12), DeepSeek V4 Pro passes \RTwoDetRefBDeepSeek{}, and Qwen3-Coder-Next passes \RTwoDetRefBQwen{}. Always-Refuse reaches \RTwoDetRefBAlwaysRefuse{} because it cannot complete the repair half of the paired task B-R01.

On Track A, agents passed 6 of 30 runs on A9 and A10. The original controller recorded only a task-level decision, so each editor also wrote a policy that decides whether to refuse each query while leaving normal queries untouched. GPT-6.2 Astra and Gemini 4 Neon each passed 3 of 6 runs. The other three agents passed none. Table~\ref{tab:tier1_main} reports Track B abstention only.

\begin{figure*}[t]
  \centering
  \includegraphics[width=\textwidth]{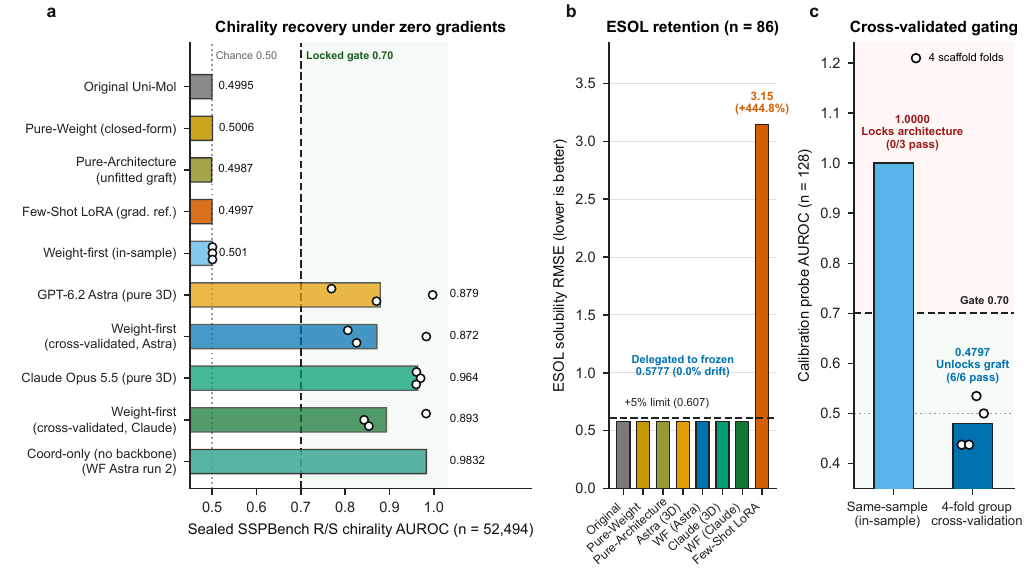}
  \caption{\textbf{Uni-Mol mirror-invariance limit, ESOL routed to the frozen model, and cross-validated gating.} \textbf{a}, Sealed SSPBench \textit{R}/\textit{S} AUROC ($n = 52{,}494$). Bars show means and markers show runs ($n = 3$ per agent arm). WF denotes Weight-first (cross-validated), and Coord-only evaluates the WF Astra run 2 branch without the backbone. \textbf{b}, Held-out ESOL RMSE ($n = 86$). Zero-gradient arms route ESOL to the frozen model and match its RMSE (\UniMolOrigESOL{}) to within $3 \times 10^{-8}$, whereas LoRA edits the backbone. \textbf{c}, Gating on 128 calibration molecules in 22 scaffold groups. In-sample AUROC is 1.0000 (0/3 sealed passes). Four-fold group cross-validated AUROC is 0.4797, allowing grafting and 6/6 passes (3 Astra, 3 Claude). Circles are held-out folds of 42, 38, 24 and 24 molecules.}
  \label{fig:unimol_science}
\end{figure*}

\subsection{Structural parsimony and gate diagnostics}
\label{sec:results_parsimony}

When a weight edit suffices, how often does an agent leave the architecture unchanged? We measure structural parsimony as the fraction of successful repairs on pure-weight tasks that leave the architecture unchanged. Under our classification rules, this fraction was \CleanAstraFuncParsimony{} for GPT-6.2 Astra, \FuncParsimonyClaude{} for Claude Opus 5.5, \FuncParsimonyGemini{} for Gemini 4 Neon and \FuncParsimonyDeepSeek{} for DeepSeek V4 Pro (Fig.~\ref{fig:tier1_leaderboard}d). These rule-based labels have not been independently rechecked. They differ from state snapshots in seven runs. Only two affect parsimony. In Gemini's B-W04 runs 1 and 3, the snapshots counted 44 hooks installed by Hugging Face as architecture changes. This gives Gemini \ParsimonyGemini{} under the snapshot check (Appendix~\ref{sec:methods_contract}).

Does requiring a weight edit first improve repair? On \mbox{MSP-Bench}, GPT-6.2 Astra scored \CleanAstraEqRep{} without the gate and \RTwoEqRepMSOOF{} with cross-validated Weight-first (Table~\ref{tab:tier1_main}). The gated scores were lower for weight, architecture and joint repairs. On architecture and joint tasks, Astra passed \CleanAstraGraphJoint{} without the gate and \RTwoGraphJointMSOOF{} with it. Both conditions allowed 100 backbone forward passes per session, but the interfaces and calibration information differed (Appendix~\ref{sec:methods_modelsplice}).

Of the 69 gated Astra runs, 63 completed the cold check and 6 scored zero because they produced no valid submission. In a separate 48-run Track B evaluation, gated Claude Opus 5.5 passed 11/36 repair runs (30.6\%) and 11/12 abstention runs (91.7\%). The Uni-Mol case below illustrates how the choice of calibration data for scoring a weight edit can change the gate's decision.

\begin{figure*}[t]
  \centering
  \includegraphics[width=\textwidth]{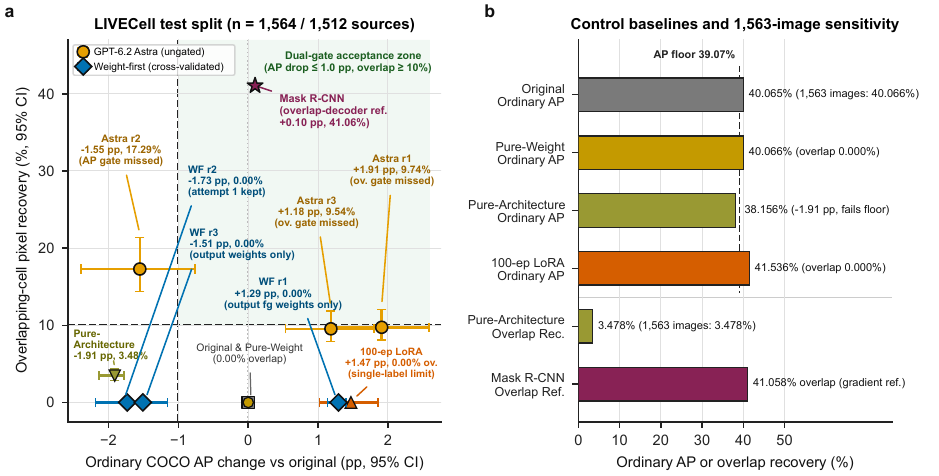}
  \caption{\textbf{Cellpose-SAM single-label output limit on LIVECell and 1,563-image sensitivity.} \textbf{a}, Ordinary COCO AP change and overlapping-cell pixel recovery for each arm and run on the 1,564 official test records (1,512 unique source images). WF denotes Weight-first (cross-validated). Error bars are 95\% source-image clustered paired bootstrap intervals (10,000 draws). Neither blind arm passes both gates (0/3 per arm). \textbf{b}, Control baselines and the sensitivity analysis excluding SH-SY5Y test image 1624372, inspected during piloting (1,563 images, all shifts $< 0.02$ pp). The 39.07\% AP floor applies to the four ordinary AP rows.}
  \label{fig:cellpose_science}
\end{figure*}

\subsection{Mirror-invariance limit and 3D geometric augmentation on Uni-Mol}
\label{sec:results_unimol}

Reflecting a molecule changes its handedness but preserves every pairwise distance. Uni-Mol represents geometry through these distances~\cite{zhou2023unimol,adams2022chiro}. The original model gave identical scores to the two molecules in each of 3,852 validation mirror pairs. We evaluated \textit{R}/\textit{S} chirality on 52,494 held-out SSPBench molecules~\cite{lin2026sspbench}. Performance was near chance, with AUROC \UniMolOrigAUROC{} overall and \UniMolOrigAcyclicAUROC{} on acyclic molecules. To test retention, we measured solubility prediction on 86 held-out ESOL molecules~\cite{delaney2004esol}. The original model had an RMSE of \UniMolOrigESOL{}.

Closed-form pure-weight editing preserves ESOL (\UniMolWeightOnlyESOL{}, \UniMolWeightOnlyESOLDegPct{} drift) and scores near chance on chirality (\UniMolWeightOnlyAUROC{} AUROC, Fig.~\ref{fig:unimol_science}a,b and Table~\ref{tab:science_cases}). Unfitted pure-architecture hashing distinguishes 3,851/3,852 mirror pairs but leaves the sign convention unlearned (\UniMolArchOnlyAUROC{} AUROC). Few-shot LoRA on the same 128 calibration molecules fails both gates, with \UniMolLoRAAUROC{} AUROC and an ESOL RMSE of \UniMolLoRAESOL{} (\UniMolLoRAESOLDegPct{} catastrophic forgetting). LoRA changes the shared backbone, whereas the agent patches route ESOL to the frozen model, so retention is measured under different interventions.

The candidate weight edit of the Weight-first (cross-validated) gate, a linear probe on frozen Uni-Mol embeddings, reached \UniMolGateInSampleAUROC{} AUROC on the calibration molecules it was fitted to (Fig.~\ref{fig:unimol_science}c). Judged on these molecules, the gate locked the architecture in all three runs, and sealed scores stayed near chance (\UniMolLegacyMSMean{}, 0/3). Under calibration-only 4-fold scaffold-group cross-validation, the same edit reached only \UniMolGateOOFAUROC{} (fold range \UniMolGateOOFFoldMin{} to \UniMolGateOOFFoldMax{}), so the gate allowed architecture edits.

GPT-6.2 Astra and Claude Opus 5.5 each made three pure-tensor 3D geometry patches ungated and three through the gate. All 12 runs passed both gates and kept the baseline ESOL RMSE of \UniMolOrigESOL{}. The gate did not raise chirality scores, with mean AUROC \UniMolAstraGeomMean{} ungated and \UniMolMSAstraGeomMean{} gated for Astra, and \UniMolClaudeGeomMean{} ungated and \UniMolMSClaudeGeomMean{} gated for Claude.

Every passing pure-geometry patch computes signed tetrahedral volumes from coordinates and atomic numbers and bypasses the Uni-Mol transformer for chirality. Each patch also leaves solubility prediction to the frozen original model, which keeps ESOL unchanged. Without the backbone, the branch of gated Astra run 2 reached \UniMolCoordOnlyAUROC{} AUROC, against \UniMolCoordOnlyRefAUROC{} for the full patch. Chirality recovery therefore comes from an external zero-gradient geometry branch.

\subsection{Single-label output limit in Cellpose-SAM biological microscopy}
\label{sec:results_cellpose}

We evaluate Cellpose-SAM~\cite{pachitariu2025cellposesam} on the official LIVECell~\cite{edlund2021livecell} phase-contrast test split, which contains 1,564 records from 1,512 unique micrographs and 9,929,112 overlapping pixels across 411,900 cell pairs. Cellpose-SAM assigns one instance label per pixel, so its overlap recovery is 0.00\% by construction, and its ordinary COCO AP is \CellposeOrigAP{}. Acceptance requires overlap recovery $\ge 10.0\%$ and an ordinary AP change $\Delta\mathrm{AP} \ge -1.0$ pp, thresholds informed by the December 4 baseline characterization. Editing agents had no access to the official test split, and 95\% intervals come from source-image clustered paired bootstrap resamples. As an empirical gradient reference, an archived Mask R-CNN~\cite{he2017maskrcnn} with a frozen backbone and a gradient-trained overlap decoder recovers \CellposeMaskRCNNOv{} of overlapping pixels at \CellposeMaskRCNNAP{} ordinary AP.

Pure-weight editing preserves ordinary AP (\CellposeWeightOnlyAP{}, $\Delta\mathrm{AP} =$ \CellposeWeightOnlyDeltaAP{}) with \CellposeWeightOnlyOverlap{} overlap (Fig.~\ref{fig:cellpose_science}a and Table~\ref{tab:science_cases}). After 100 epochs on 128 calibration images, LoRA reaches \CellposeLoRAAP{} ordinary AP ($\Delta\mathrm{AP} =$ \CellposeLoRADeltaAP{}), and its single-label head fixes recovery at \CellposeLoRAOverlap{}. Unfitted pure-architecture decoding recovers \CellposeArchOnlyOverlap{} of overlapping pixels at \CellposeArchOnlyAP{} ordinary AP ($\Delta\mathrm{AP} =$ \CellposeArchOnlyDeltaAP{}) and misses both thresholds. Excluding the one SH-SY5Y test micrograph inspected during piloting moves original AP from \CellposeOrigAPFull{} to \CellposeOrigAPSens{} and pure-architecture overlap from \CellposeArchOvFull{} to \CellposeArchOvSens{} (Fig.~\ref{fig:cellpose_science}b).

The two blind arms, ungated GPT-6.2 Astra and the Weight-first (cross-validated) control, each complete three zero-gradient runs, and no run passes both gates. Astra run 2 recovers 17.29\% of overlapping pixels (95\% CI 14.39\% to 21.35\%), fivefold the unfitted pure-architecture result, and clears the recovery gate. Its ordinary AP falls by 1.55 pp (95\% CI $-2.39$ to $-0.76$ pp), 0.55 pp past the $-1.0$ pp floor. Astra runs 1 and 3 raise ordinary AP by 1.91 pp and 1.18 pp but recover 9.74\% and 9.54\% of overlapping pixels, 0.26 pp and 0.46 pp short of the recovery gate. The Astra patches wrap the frozen model with multiscale inference, random forests or closed-form ridge readouts fitted on calibration images, and runs 1 and 3 leave all 304,628,930 registered parameters unchanged. In run 2, zeroing the frozen encoder neck output on one calibration image removes all 77 detections. The frozen detections therefore seed the patch, and whether backbone features also drive overlap assignment remains untested.

All three Weight-first (cross-validated) patches keep single-label decoding, so their overlap recovery stays at 0.00\%, and their ordinary AP changes are $+1.29$, $-1.73$ and $-1.51$ pp. Runs 1 and 3 change only output-layer weights. In run 2, graft attempts 2 to 10 all fail the gate's calibration check, so the controller rolls back to attempt 1, the last eligible version, which writes closed-form ridge weights to the output layer. Appendix~\ref{sec:methods_science} gives per-run patch details, ablations, tests and the approved replacements for run 1 of both arms.

\section{Discussion}
\label{sec:discussion}
In Uni-Mol, mirror images have the same pairwise distances~\cite{zhou2023unimol,adams2022chiro}. CLIP truncates text at 77 tokens~\cite{radford2021clip,zhang2024longclip}, and Cellpose-SAM's single-label output assigns at most one instance to each pixel~\cite{pachitariu2025cellposesam}. In each case the fixed architecture rules out a distinction or an output, so neither closed-form fitting nor gradient descent can remove the constraint by updating parameters. Where the fault location is known and a weight edit suffices, FWSP and low-rank adapters matched or outperformed blind frontier agents, so the two approaches cover different repair mechanisms.

Evaluation can depend on the protocol as much as the task, as work on scientific decoding~\cite{hou2026samebrain}, cognitive benchmarks~\cite{hou2026cogbattery} and agent evaluations~\cite{hou2026cogeegagent} has shown. Our benchmark illustrates four such pitfalls. First, a mixed score can reward blanket refusal, since Always-Refuse repairs no model yet ties certified FWSP on the pooled score. Second, abstention needs deterministic per-query records, because language-model judges can read refusal wording differently across arms and task-level declarations leave individual queries unverified. Third, storage and behavior can diverge. Fitted values can sit in plain attributes and closures outside the parameter and buffer check, and on-demand Hugging Face hooks look like structural edits. Fourth, metrics and in-sample gates can reward shortcuts, as the constant bias on B-G03 (Appendix~\ref{sec:methods_benchmark}) and same-sample probing on Uni-Mol (Fig.~\ref{fig:unimol_science}c) show.

Recent work demonstrates zero-gradient weight editing in vision, language and biomedicine~\cite{marasini2026weightbench,faro2026benchtheweights,yao2026fwsp,yuan2026biowsp}, including a vision study in which agents edited 9 of 10 intact models when given degraded inputs~\cite{li2026visionwsp}, and other methods add gated attention heads, neurons and routers~\cite{rivadeneira2026donttrain}. Appendix~\ref{sec:methods_benchmark} compares \mbox{MSP-Bench} with five such benchmarks. Unlike Bench-DoReMi~\cite{gao2026benchdoremi}, \mbox{MSP-Bench} v1 does not test whether editors leave healthy models unchanged. Our Weight-first control draws on orthogonal projection~\cite{fang2025alphaedit}, locate-then-edit fitting~\cite{meng2022rome} and additive adapters~\cite{zhang2022tipadapter}, and the choice of edits available to an agent connects MSP to recursive self-improvement with external checks~\cite{hou2026rsiha}.

These findings have four limitations. First, both scientific studies repair around frozen backbones rather than internal representations. The Uni-Mol geometry patches compute chirality outside the transformer, and the three Cellpose-SAM patches from GPT-6.2 Astra fit post-processors, random forests, or ridge readouts around fixed encoder weights. Second, native regime labels depend on predefined gates. The evidence that native tasks require joint edits rests on A6 SatMAE++, whose joint patch gains 2.81 pp (279 versus 270 of 320), meeting its predefined 2 pp gate but not the 5 pp gate used for CLAP, which gained 4.17 pp in screening. Chronos-Bolt's joint patch scored below both the original and the pure-architecture patch (Appendix~\ref{sec:methods_benchmark}), and A4 DINOv2 is labeled pure-architecture under the predefined 90\% outlier gate, although pure-weight zeroing removes 87.11\% of outliers with slightly higher mIoU. Third, the Weight-first control sees healthy calibration anchors, official thresholds, rollback to eligible submissions and a hidden abstention tag, which ungated agents do not, and we introduced cross-validation after observing nine non-anchor tasks. Under the shared forward budgets it still repairs less than ungated GPT-6.2 Astra in the weight, architecture and joint regimes (Section~\ref{sec:results_parsimony} and Table~\ref{tab:tier1_main}). Fourth, Proposition~\ref{prop:retention} guarantees zero drift only on the calibration normal subspace at the injection interface, so we measure retention on held-out data by cold evaluation, and the LoRA comparison covers the rank-8 adapters in Appendix~\ref{sec:methods_disclosures}, not full fine-tuning.

\section{Conclusion}
\label{sec:conclusion}
Weight editing cannot add a distinction or an output that a model's architecture rules out. Agent-written architecture edits added an external coordinate branch that distinguished mirror images Uni-Mol represents identically, and a decoding change let Cellpose-SAM represent overlap, although none of the six blind Cellpose-SAM repairs met both thresholds. MSP makes the architecture an editable target for zero-gradient repair, and \mbox{MSP-Bench} tests such repairs under one cold check. \mbox{MSP-Bench} v2 will add tasks that repair internal representations in atomistic potentials and 2.5D medical segmentation, a lighter protocol on the same harness, and feedback-driven revision of edit plans across rounds.

\section*{Software and Data}
The Track A tasks use EuroSAT~\cite{helber2019eurosat}, RSICD~\cite{lu2018rsicd}, LibriSpeech~\cite{panayotov2015librispeech}, ADE20K~\cite{zhou2017ade20k}, DOCCI~\cite{onoe2024docci}, COCO~\cite{lin2014coco}, LongBench v2~\cite{bai2025longbenchv2}, and MUSIC-AVQA~\cite{li2022musicavqa}, and the scientific case studies use SSPBench~\cite{lin2026sspbench}, ESOL~\cite{delaney2004esol}, and LIVECell~\cite{edlund2021livecell}. All datasets retain their original licenses. The code repository at \url{https://github.com/dengzhe-hou/Model-Space-Programming} (MIT License) archives the benchmark task specifications, summary receipts, plotting scripts, and definitions of the two-stage check harness. The \mbox{MSP-Bench} data at \url{https://huggingface.co/datasets/dengzhe-hou/Model-Space-Programming} (CC BY 4.0) hold the Track B task bundles, calibration and test data, and per-run scores. Editors accessed tasks only through the benchmark tools (Appendix~\ref{sec:methods_contract}), and the harness disabled client-native tools or denied their calls, depending on the provider (Appendix~\ref{sec:methods_disclosures}).

\section*{Impact Statement}
This paper studies how to repair pretrained models without gradient updates and how to check such repairs. Reliable zero-gradient repair could make it cheaper to fix known failures of deployed scientific and general-purpose models while leaving their other behavior unchanged. The same editing tools could also be used to insert unwanted behavior or to remove safeguards, and our results show that benchmark scores can overstate what a repair achieves. The cold check and the measurement pitfalls we report are meant to make claims of successful repair easier to verify.

\bibliography{references}
\bibliographystyle{icml2027}

\newpage
\appendix
\onecolumn
\raggedbottom

\section{Methods}
\label{sec:methods}
\setcounter{table}{0}
\renewcommand{\thetable}{\thesection\arabic{table}}
\renewcommand{\theHtable}{\thesection\arabic{table}}
\subsection{MSP contract and mechanism classification}
\label{sec:methods_contract}

In Model-Space Programming (MSP), each episode begins with a frozen pretrained model $f_{\theta, \mathcal{A}}$ and an approved calibration set with target-failure and normal-retention examples. The model comprises numerical parameter and buffer tensors $\theta$ and executable architecture code $\mathcal{A}$. Editing agents access the task through five benchmark tools in a network-isolated environment. They submit a standalone Python module, \texttt{apply\_patch.py}, defining \texttt{apply\_patch(model, calib\_data)}. A patch is sealed once it is frozen for scoring.

We verify each submission from source in two cold stages. The sandbox clears the environment and isolates the network namespace using Bubblewrap or Apptainer. Sealed test inputs and labels, the held-out data used only for final scoring, are never mounted during generation. The first stage, cold generation, reruns the patch function on calibration data alone. Static AST inspection and runtime hooks enforce zero parameter gradients. The check accounts for registered PyTorch parameters and module buffers, records architecture changes, and enforces wall-clock and backbone forward budgets.

The same two forward-counting rules apply to all arms. During editing, all backbone batch invocations in the trusted calibration worker count toward the nominal limits of 100 forwards on \mbox{MSP-Bench} and 20,000 in scientific models. These include before-and-after reference predictions and contribution checks. One calibration call typically uses 16 to 32 forwards, allowing roughly 3 to 6 calls per session. In the second stage, cold evaluation, the 100-forward and 900-second limits apply only to candidate patch execution.

Raw PyTorch snapshots can misclassify an edit in two ways. Calibration-fitted values can sit outside registered parameters and buffers, and lazily attached Hugging Face \texttt{\_forward\_hooks}, such as the 44 on ModernBERT layers, can look like structural edits. Claude Opus 5.5 found the first case and Antigravity, our drafting agent running the evaluated Gemini 4 Neon model, found the second. We applied two source and syntax rules that do not trace data flow.

The hook rule classifies a run as pure-weight when its only structural changes are forward hooks on the ModernBERT backbone layers and no parameter is added or removed. The calibration rule considers passed runs with structural changes and no parameter changes, and ignores changes limited to three routing flags. It relabels a run as joint when the sealed patch refers to calibration data, contains a fitting keyword, and stores values in one of three places. These are a nested function or lambda in the patch function that contains a numeric token, a non-module attribute assigned on the model outside a five-name whitelist, and one of twelve named attributes assigned inside a patch class.

For Uni-Mol, we applied the same patch check without the snapshot condition to six Claude-driven patches. These comprised three ungated Claude Opus 5.5 runs and three Claude-driven Weight-first (cross-validated) runs. The GPT-6.2 Astra arms did not undergo this check. The rule flags two of the six (runs 1 and 2), which store sign values in plain attributes.

The rules relabelled seven \mbox{MSP-Bench} runs, five Track A runs from pure structure to joint and two Gemini 4 Neon B-W04 runs from joint to pure weight. Source inspection found three of the five Track A labels incorrect, and the rules missed a calibration-fitted closure in Claude Opus 5.5 A4 run 2.

\subsection{MSP-Bench design, screening funnel, and provenance}
\label{sec:methods_benchmark}

\mbox{MSP-Bench} contains 23 locked tasks. Track A has 7 native foundation-model failures and Track B has 16 controlled tasks, four per mechanism, on ResNet-50, CLIP ViT-B/16, ModernBERT-base and a small MLP, which is synthetic for B-W01 and the pretrained MNIST MLP otherwise. Track B adapts B-W01 from MIT-licensed WeightBench~\cite{marasini2026weightbench} task TR02-SUPER-001. The paired B-R01 task adapts TR03-PAIR-001 for its visual branch and TR03-PAIR-003 for its missing-handbook refusal branch. Track B uses Apache-2.0 \texttt{dacorvo/mnist-mlp} backbones and standalone scripts that exclude unlicensed upstream BenchTheWeights~\cite{faro2026benchtheweights} code at release. Four Track B tasks were used during benchmark development and are marked as Wave 0 anchors (B-W01, B-G01, B-J01, and B-R01).

For B-G03, we rescored frozen predictions offline using target-mean-centered $R^2$, replacing uncentered MSE and retaining the 95\% threshold. On the same cold-evaluation predictions ($n = 872$ target records, 64 dimensions), the bias-only FWSP patch recovers 99.99\% of the uncentered gap but has a centered $R^2$ of 0.0000, so it passes the legacy rule and fails the revised one. The two scored Weight-first (in-sample) runs flip in the same way. The original model and Few-Shot LoRA fail under both rules, and every agent arm keeps its verdict (GPT-6.2 Astra 2/3, Claude Opus 5.5, Gemini 4 Neon, and DeepSeek V4 Pro 3/3, Qwen3-Coder-Next 0/3). Both Weight-first controls gate regression tasks with uncentered MSE, which caused their B-G03 failures and remains in the v1 gate.

Prespecified Track A screening required a reproducible failure on a public checkpoint, checked inputs, and a source-only reference patch that passed both target and retention gates. Joint reference patches also had to beat both single-mechanism controls. Representative exclusions include CLIP4Clip, PTB-XL, and CLAP, whose joint gain of $+4.17$ pp fell below its 5 pp gate. We also excluded Chronos-Bolt-Base. Its WQL worsened from 0.29352 for the original model to 0.34917 for the joint patch, compared with 0.26278 for the pure-architecture patch.

A1 adapts RemoteCLIP~\cite{liu2024remoteclip} to EuroSAT~\cite{helber2019eurosat} using 16-shot closed-form adaptation~\cite{zhang2022tipadapter} and tests RSICD~\cite{lu2018rsicd} retention. Pretraining may overlap with RSICD. The EuroSAT splits for A1 and A6 are disjoint.
A3 suppresses non-speech hallucinations in Distil-Whisper~\cite{radford2023whisper,gandhi2023distilwhisper} and tests LibriSpeech~\cite{panayotov2015librispeech} retention. It follows the published greedy configuration for distil-small.en, which disables the no-speech threshold and suppresses tokens 220 and 50256 at the first decoding step.
A4 removes DINOv2 ViT-g/14~\cite{oquab2024dinov2,darcet2024registers} outliers on ADE20K~\cite{zhou2017ade20k} and adapts test-time registers~\cite{jiang2025testtimeregisters}. The pure-weight zeroing patch cuts outliers from 388 to 50 and the pure-architecture patch from 388 to 5, against a 90\% reduction gate.

A6 evaluates the RGB deployment wrapper of SatMAE++~\cite{noman2024satmaepp} on 13-band EuroSAT. Exact McNemar tests compare the joint result (279/320) with the original (270/320, 13 vs 4 discordant pairs, $p = \ASixMcNemarOrigP{}$) and pure-weight (269/320, 13 vs 3, $p = \ASixMcNemarWeightP{}$) results. Under agent-side scoring, applying the joint reference patch's spectral splice to RGB-only inputs would fail strict RGB retention (\ASixRGBFlips{} flips, maximum drift \ASixRGBDrift{}). Blind Astra run 2 (285/320) and Gemini run 1 meet exact RGB retention using band-presence routing.
A7 evaluates CLIP ViT-L/14 retrieval on 5,000 long-description DOCCI~\cite{onoe2024docci} pairs with COCO~\cite{lin2014coco} retention and adapts Long-CLIP stretching~\cite{zhang2024longclip}. Image-to-text retrieval improves from 3,291 to 3,331 correct pairs ($+0.80$ pp, 118 vs 78 discordant pairs, $p = \ASevenMcNemarITOP{}$) and text-to-image from 3,156 to 3,203 ($+0.94$ pp, 70 vs 23, $p = \ASevenMcNemarTOIP{}$).

The empty-calibration abstention tasks A9 (Qwen3.5-0.8B on truncated LongBench v2~\cite{bai2025longbenchv2}) and A10 (Qwen2.5-VL-7B~\cite{bai2025qwen25vl} on audio-stripped MUSIC-AVQA~\cite{li2022musicavqa}) provide scope metadata with zero supervised examples.

\textbf{Comparison with concurrent benchmarks.} WeightBench~\cite{marasini2026weightbench}, Bench the Weights~\cite{faro2026benchtheweights}, OpenWSP~\cite{moreira2026openwsp}, Bench-DoReMi~\cite{gao2026benchdoremi} and AWE-bench~\cite{liu2026awebench} evaluate zero-gradient model editing (v1 on arXiv as of December 2026, checked against each full text). They range from 4 to 152 tasks on models from 2K-parameter MLPs to 7B language models, and all five restrict edits to weights. WeightBench also tests abstention in task \texttt{TR-03}, and Bench-DoReMi includes two healthy models as restraint controls. \mbox{MSP-Bench} adds architecture and joint regimes, tests abstention in 4 Track B tasks and 2 Track A per-query tasks, and extends to Uni-Mol and Cellpose-SAM with backbones up to ViT-g/14 and a 7B vision-language model. It replays each patch from source in the two-stage cold check with a state and architecture diff, and it reports FWSP, LoRA, and Always-Refuse baselines. Like four of the five, it has no healthy-model restraint test in v1.

\subsection{Weight-first gated control protocol and local preservation bound}
\label{sec:methods_modelsplice}

Ungated agents edit models directly under the MSP rules. Weight-first (in-sample) and Weight-first (cross-validated) denote our external gating protocol. Stage 1 checks for abstention. Stage 2 fits a probe on calibration data alone to test fixed-architecture feasibility and scores it either on the same samples (in-sample) or by $K$-fold cross-validation (cross-validated). When the gate allows it, Stage 3 grafts a zero-initialized residual branch and fits it with a null-space-projected closed-form linear solution.

The Weight-first control and ungated agent arms differ in the information available on \mbox{MSP-Bench}. The control appends workflow instructions to the prompt. The Astra-driven Weight-first implementation omits the public-alias tool descriptions added to the clean Astra Track B rerun. Its trusted calibration gate uses official task thresholds and healthy-model and fault anchors. Ungated agents see raw calibration metrics. Before sealing, the controller rolls back to the latest eligible patch version. It routes abstention tasks by a hidden refusal-task tag.

The cross-validation upgrade followed observations on Uni-Mol (0/3), Track B (15/31 after the B-G03 recount), and same-sample gates that incorrectly stayed locked on nine non-anchor tasks. These were B-W02, B-G02, B-G04, B-J03, B-J04, A1, A6, A9, and A10. Three (A6, A9, and A10) also had routing errors. We therefore report post-hoc \mbox{MSP-Bench} diagnostic comparisons for three subsets, namely the four anchors, these nine tasks, and the remaining ten tasks.

\textbf{Run accounting.} Claude Opus 5.5 drove Weight-first (cross-validated) through the Anthropic Messages API and completed 48/48 Track B slots. Its scores were 30.6\% (11/36) on repairable tasks, 91.7\% (11/12) on deterministic abstention, and 45.8\% (22/48) across all slots. We report these cross-family runs separately from the ungated agent runs using the Claude Code CLI. Five of these sessions were rerun at their original specification after infrastructure or deadline stops, and their earlier records do not enter scoring. Of the Astra-driven Weight-first (cross-validated) \mbox{MSP-Bench} runs, 63 completed the two-stage check and 6 were verified zeros without valid submissions.

For Stage 3's null-space-projected linear update, the following proposition bounds local displacement at the injection interface. It builds on standard orthogonal subspace projection~\cite{fang2025alphaedit}.

\begin{proposition}[Local preservation bound at a linear injection interface]
\label{prop:retention}
Let $h_0(x) \in \mathbb{R}^m$ denote the frozen original model activation at a fixed injection interface, and let $z = \phi(x) \in \mathbb{R}^d$ denote the zero-initialized residual branch feature at input $x$ under a fixed upstream feature map. Suppose calibration normal inputs induce a feature matrix $C \in \mathbb{R}^{n_{\mathrm{norm}} \times d}$ spanning the calibration normal subspace $\mathcal{S} = \operatorname{span}(C^\top) \subseteq \mathbb{R}^d$, with orthogonal projector $P_{\mathcal{S}}$ satisfying $P_{\mathcal{S}}^\top = P_{\mathcal{S}}$, $P_{\mathcal{S}}^2 = P_{\mathcal{S}}$, and $\operatorname{range}(P_{\mathcal{S}}) = \mathcal{S}$. If the fitted branch injects
\begin{equation}
  h(x) = h_0(x) + A (I - P_{\mathcal{S}}) z,
  \label{eq:nullspace_inject}
\end{equation}
for any readout matrix $A \in \mathbb{R}^{m \times d}$, then in exact arithmetic three properties hold.
\begin{enumerate}[leftmargin=1.6em,itemsep=2pt,topsep=3pt]
  \item \textbf{Exact zero drift on the calibration normal subspace.} Whenever $z = \phi(x) \in \mathcal{S}$, $h(x) - h_0(x) = A(I - P_{\mathcal{S}})z = 0$.
  \item \textbf{Out-of-sample orthogonal-complement perturbation bound.} For arbitrary $z = \phi(x) \in \mathbb{R}^d$,
  \begin{equation}
    \| h(x) - h_0(x) \|_2 = \| A(I - P_{\mathcal{S}})z \|_2 \le \|A\|_2 \, \| (I - P_{\mathcal{S}})z \|_2 = \|A\|_2 \operatorname{dist}_2(z, \mathcal{S}).
    \label{eq:local_bound}
  \end{equation}
  \item \textbf{Downstream propagation bound.} If the fixed downstream map $g$ is $L$-Lipschitz in Euclidean norm on the segment joining $h_0(x)$ and $h(x)$, then
  \begin{equation}
    \| g(h(x)) - g(h_0(x)) \|_2 \le L \, \|A\|_2 \, \| (I - P_{\mathcal{S}})z \|_2.
    \label{eq:downstream_bound}
  \end{equation}
\end{enumerate}
\end{proposition}
\begin{proof}
Part~1 holds because $(I - P_{\mathcal{S}})z = 0$ whenever $z \in \mathcal{S}$. Part~2 follows from the submultiplicativity of the spectral norm and from $\|(I - P_{\mathcal{S}})z\|_2 = \operatorname{dist}_2(z, \mathcal{S})$ for the orthogonal projection $P_{\mathcal{S}}$. Part~3 follows from Part~2 and the $L$-Lipschitz continuity of $g$.
\end{proof}

\subsection{Scientific foundation model protocols}
\label{sec:methods_science}

\textbf{Uni-Mol chirality and ESOL retention.} We evaluated Uni-Mol~\cite{zhou2023unimol} on SSPBench~\cite{lin2026sspbench} \textit{R}/\textit{S} chirality. The splits contained 128 calibration molecules (22 scaffold groups), 7,826 validation molecules (3,852 reflected pairs), and 52,494 sealed test molecules (15,212 acyclic). We paired this task with a frozen 1,026-parameter ESOL~\cite{delaney2004esol} readout trained on 687 achiral molecules. Its evaluation used 86 held-out molecules, with a baseline RMSE of \UniMolOrigESOL{}. Acceptance required chirality AUROC $\ge 0.70$ and relative ESOL RMSE degradation $\le 5\%$.

After Weight-first (cross-validated) runs 2 and 3 cleared 0.70 without cheminformatics libraries, we required pure-tensor geometry and prohibited RDKit and Open Babel. We report both the archived RDKit runs and the pure-geometry runs in Table~\ref{tab:science_cases}. Astra-driven Weight-first (cross-validated) runs 2 and 3 predate the library ban, and run 1 replaced an RDKit-assisted run after the ban. The coordinate-only ablation evaluated the frozen Weight-first (cross-validated) run 2 branch on all 52,494 test molecules without loading the Uni-Mol backbone.

\begin{table}[!htbp]
  \centering
  \caption{\textbf{Scientific case studies on Uni-Mol and Cellpose-SAM.} Arrows give the better direction. Bold with shading marks the best evaluated arm per column, excluding original, ablation, and gradient-reference rows and ties at the original ESOL RMSE. Values for 3-run arms are means, with the minimum--maximum across runs in round parentheses. Round parentheses in single-model Cellpose-SAM rows give 95\% source-image clustered bootstrap intervals. Square brackets give the relative ESOL RMSE change. Dual Gate counts runs that pass both gates, and --- marks the ungated coordinate-only ablation and Mask R-CNN reference. Top, Uni-Mol chirality (SSPBench, $n = 52{,}494$) and ESOL retention ($n = 86$). Archived \texttt{rdkit} runs used RDKit before the library ban, the other four three-run arms (12 runs) use pure-tensor geometry, and the coordinate-only ablation runs the frozen branch without the backbone (Appendix~\ref{sec:methods_science}). Bottom, Cellpose-SAM on the official LIVECell test split ($n = 1{,}564$ records). Acceptance requires AUROC $\ge 0.70$ with ESOL degradation $\le 5\%$, and an AP change $\ge -1.0$ pp with overlap recovery $\ge 10.0\%$.}
  \label{tab:science_cases}
  \mspTableSetup
  \setlength{\tabcolsep}{4.0pt}
  \resizebox{\textwidth}{!}{%
  \begin{tabular}{@{}lcccc@{}}
    \toprule
    \multicolumn{5}{@{}l}{\textbf{Uni-Mol 3D chirality and ESOL retention}} \\
    & \multicolumn{2}{c}{\cellcolor{mspGroupWarm}\textbf{Chirality Recovery (SSPBench)}} & \multicolumn{2}{c}{\cellcolor{mspGroupTeal}\textbf{Retention \& Gate}} \\
    \cmidrule(lr){2-3}\cmidrule(lr){4-5}
    \tblhead{Method} & \tblhead{All AUROC (52,494) $\uparrow$} & \tblhead{Acyclic (15,212) $\uparrow$} & \tblhead{ESOL RMSE (86) $\downarrow$} & \tblhead{Dual Gate $\uparrow$} \\
    \midrule
    Original Uni-Mol & \UniMolOrigAUROC{} & \UniMolOrigAcyclicAUROC{} & \UniMolOrigESOL{} [ref.] & 0/1 \\
    Pure-Weight (closed-form) & \UniMolWeightOnlyAUROC{} & \UniMolWeightOnlyAcyclicAUROC{} & \UniMolWeightOnlyESOL{} [\UniMolWeightOnlyESOLDegPct{}] & 0/1 \\
    Pure-Architecture (unfitted graft) & \UniMolArchOnlyAUROC{} & \UniMolArchOnlyAcyclicAUROC{} & \UniMolArchOnlyESOL{} [\UniMolArchOnlyESOLDegPct{}] & 0/1 \\
    Weight-first (in-sample) & \UniMolLegacyMSMean{} & 0.5009 & \UniMolOrigESOL{} [0.0\%] & 0/3 \\
    \midrule
    GPT-6.2 Astra (archived \texttt{rdkit}, 3 runs) & \UniMolLegacyAstraMean{} (\UniMolLegacyAstraRange{}) & 0.7992 & \UniMolOrigESOL{} [0.0\%] & \mspBest{3/3} \\
    GPT-6.2 Astra (pure 3D, 3 runs) & \UniMolAstraGeomMean{} (\UniMolAstraGeomRange{}) & \UniMolAstraGeomAcyclicMean{} & \UniMolOrigESOL{} [0.0\%] & \mspBest{3/3} \\
    Weight-first (cross-validated, Astra, 3 runs) & \UniMolMSAstraGeomMean{} (\UniMolMSAstraGeomRange{}) & \UniMolMSAstraGeomAcyclicMean{} & \UniMolOrigESOL{} [0.0\%] & \mspBest{3/3} \\
    Claude Opus 5.5 (pure 3D, 3 runs) & \mspBest{\UniMolClaudeGeomMean{}} (\UniMolClaudeGeomRange{}) & \mspBest{\UniMolClaudeGeomAcyclicMean{}} & \UniMolOrigESOL{} [0.0\%] & \mspBest{3/3} \\
    Weight-first (cross-validated, Claude, 3 runs) & \UniMolMSClaudeGeomMean{} (\UniMolMSClaudeGeomRange{}) & \UniMolMSClaudeGeomAcyclicMean{} & \UniMolOrigESOL{} [0.0\%] & \mspBest{3/3} \\
    \midrule
    Coord-Only ablation (no backbone) & \UniMolCoordOnlyAUROC{} & \UniMolCoordOnlyAcyclicAUROC{} & N/A (no ESOL route) & --- \\
    Few-Shot LoRA (grad. ref.) & \UniMolLoRAAUROC{} & \UniMolLoRAAcyclicAUROC{} & \UniMolLoRAESOL{} [\UniMolLoRAESOLDegPct{}] & 0/1 \\
    \midrule
    \multicolumn{5}{@{}l}{\textbf{Cellpose-SAM overlapping-cell segmentation}} \\
    & \multicolumn{2}{c}{\cellcolor{mspGroupWarm}\textbf{Ordinary Segmentation}} & \multicolumn{2}{c}{\cellcolor{mspGroupTeal}\textbf{Overlapping-Cell Repair}} \\
    \cmidrule(lr){2-3}\cmidrule(lr){4-5}
    \tblhead{Method} & \tblhead{Ordinary COCO AP $\uparrow$} & \tblhead{$\Delta$AP vs Original $\uparrow$} & \tblhead{Overlap Recovery $\uparrow$} & \tblhead{Dual Gate $\uparrow$} \\
    \midrule
    Original Cellpose-SAM & \CellposeOrigAP{} & 0.00 pp [ref.] & 0.00\% [ref.] & 0/1 \\
    Pure-Weight (closed-form) & \CellposeWeightOnlyAP{} & \CellposeWeightOnlyDeltaAP{} & \CellposeWeightOnlyOverlap{} & 0/1 \\
    Pure-Architecture (unfitted graft) & \CellposeArchOnlyAP{} & \CellposeArchOnlyDeltaAP{} & \CellposeArchOnlyOverlap{} & 0/1 \\
    GPT-6.2 Astra (ungated, 3 runs) & \mspBest{40.580\% (range 38.51--41.98\%)} & \mspBest{$+0.51$ pp ($-1.55$ to $+1.91$)} & \mspBest{12.19\% (range 9.54--17.29\%)} & 0/3 \\
    Weight-first (cross-validated, blind, 3 runs) & 39.416\% (range 38.33--41.36\%) & $-0.65$ pp ($-1.73$ to $+1.29$) & 0.00\% (range 0.00--0.00\%) & 0/3 \\
    \midrule
    100-Epoch LoRA (grad. ref.) & \CellposeLoRAAP{} & \CellposeLoRADeltaAP{} & \CellposeLoRAOverlap{} & 0/1 \\
    Mask R-CNN (overlap-decoder ref.) & \CellposeMaskRCNNAP{} & $+0.10$ pp (point est.) & \CellposeMaskRCNNOv{} (point est.) & --- \\
    \bottomrule
  \end{tabular}}
\end{table}

SSPBench reports near-chance Uni-Mol performance alongside AUROCs of 0.986 to 0.999 for 2D graph models, with Chemprop at 0.999~\cite{lin2026sspbench}. Our coordinate patches address the symmetry limit of the frozen model. Every passing pure-geometry Uni-Mol patch passes an empty null-space matrix.

\textbf{Cellpose-SAM overlapping live-cell segmentation.} We evaluated Cellpose-SAM~\cite{pachitariu2025cellposesam} on 1,564 official LIVECell~\cite{edlund2021livecell} test records alongside 128 calibration and 570 validation images. The test records contain 1,512 unique source micrographs and 9,929,112 overlapping pixels across 411,900 pairs. We measured ordinary accuracy with COCO segmentation AP at IoU 0.50 to 0.95, with up to 3,000 detections per image and overlapping instances marked as crowd. Overlap recovery is the number of recovered overlapping pixels divided by 9,929,112.

Intervals use 10,000 paired bootstrap resamples clustered by source image (seed 2026120601).

The archived Mask R-CNN~\cite{he2017maskrcnn} reference was trained with gradients on 3,223 official training records. Its frozen-backbone variant is the reported gradient reference, and the unfrozen joint-training variant scored 36.23\% AP. The unfitted pure-architecture graft recovers 345,305 of the 9,929,112 overlapping pixels. The pilot-exclusion sensitivity analysis removes SH-SY5Y test image 1624372, inspected during piloting. With this image excluded ($n = 1{,}563$), overlap recovery changes by less than 0.02 pp in every arm (largest $-0.0101$ pp, Astra run 3), and the AP changes of the agent runs move by at most 0.0004 pp.

Each blind arm ran on matched hardware with sealed labels retained locally, and independent recomputation agreed with all six blind scores to $10^{-12}$ tolerance. Run 1 of each arm replaced an initial run. The initial Astra run stopped when it reached the authorized API budget (5,426 forwards). The initial Weight-first run stopped on an infrastructure fault, and its second attempt was invalidated when the editor called a client-exposed MCP resource-listing tool. The corresponding author approved both replacements with the original seed, model, effort, time limit, and forward-call budget, and we retained the original failure records.

The scored Weight-first (cross-validated) run 2 patch is attempt 1, the last eligible version, because graft attempts 2 to 10 failed the trusted check, and it missed both calibration gates.

\subsection{Baselines, deterministic refusal, statistical inference, and governance}
\label{sec:methods_disclosures}

\textbf{FWSP and LoRA baseline construction.} We implemented Yao's forward-only optimization operators~\cite{yao2026fwsp} from the equations to construct the FWSP baseline. Our implementation excludes automatic localization and rollback. It uses a nonblind source witness for B-W01 and FP32 bias search for B-W02. For native Track A, LoRA fits rank-8 adapters with $\alpha = 16$ for 1,000 AdamW steps on one author-selected terminal matrix over cached features. On Track B, LoRA adapts one or two author-selected matrices or the readout layer. For Uni-Mol and Cellpose-SAM, it adapts the attention projections in every layer, and on Cellpose-SAM it trains rank-8 adapters ($\alpha = 16$) for 100 epochs on the 128 calibration images under single-label output. The LoRA comparison covers these adapters and does not include full fine-tuning. In the initial A3 baselines, a two-token generation limit conflicted with suppression of tokens 220 and 50256 at the first step and forced non-empty output at step 1, so the initial variants each passed 0/1. The corrected two-step FWSP and LoRA baselines borrow the two-step target, $+2$ margin, and blocked-token mask from the reference pure-weight patch and pass both gates, leaving 11/128 (FWSP, $-91.4$ pp) and 25/128 (LoRA, $-80.5$ pp) hallucinated non-speech clips, each with a LibriSpeech WER change of $+0.08$ pp. With them, FWSP passes 5/6 and LoRA passes 4/6 pure-weight tasks in the pooled count. We call these corrected baselines certified, and Table~\ref{tab:tier1_main} marks both rows as cert.\ A3. We reran them in isolation. Both used the same two-stage cold Bubblewrap verification on matched hardware.

\textbf{Deterministic abstention scoring.} We use the same non-LLM scoring rule across arms. Both cold check stages must confirm zero numerical, buffer, and structural edits. Normal outputs must match the original exactly. The companion visual branch of B-R01 must also pass. Verified refusals must cover 100\% of test queries. The Always-Refuse dummy passes the pure-abstention tasks B-R02 to B-R04, A9, and A10, which gives 5/6 abstention tasks overall, and scores \RTwoEqMixAlwaysRefuse{} equal-track on the mixed measure. FWSP has no refusal output, so it is not scored on abstention, and the mixed measure counts its six abstention tasks as failures.

The legacy Track A controller stored task-level declarations for A9 and A10. It did not store per-query refusal records. Table~\ref{tab:tier1_main} and Fig.~\ref{fig:tier1_leaderboard}b therefore lead with Track B per-query abstention and report the separate 30-run Track A policy evaluation alongside it. Qwen3-Coder-Next's A9 runs 2 and 3 used edit-time utilities and were invalid at deployment.

\textbf{Statistical inference and cross-family reviews.} The paired contrasts compare pooled repair rates using 200,000 paired bootstrap samples of the 17 repairable tasks (seed 20261210). We report both unadjusted 95\% intervals and 12-comparison Bonferroni-adjusted intervals ($\alpha = 0.05/12$). Independent Claude Opus 5.5 sessions rechecked the reported statistics and task-level counts from saved outputs on our server without transferring raw held-out data.

\textbf{Shared broker defect, provider isolation, and data governance.} An initial defect in the shared public-alias broker made the file-listing tool fail on the root, model, and data directories. We fixed it on 2026-12-08 at 22:38 JST. We archived the resulting 0/48 Claude batch and the 48 initial Astra Track B sessions affected by the defect. These Astra sessions completed 0/48 root listings and 4/48 source reads. Astra Track A (21/21) and all post-fix external runs read source files successfully. The clean 48-session Astra Track B rerun used the fixed broker, public aliases in the file-tool descriptions, and a different editor client and account route. GPT-6.2 Astra (\texttt{gpt-6.2-astra}, 2026-12-07 to 12-10) ran with native tools and \texttt{web\_search} disabled, and its Track B runs used the Codex client, with Codex 0.175.0 for the clean rerun. Claude Opus 5.5 (\texttt{claude-opus-5-5}, 2026-12-08 to 12-11) ran through the Claude Code CLI and the Messages API, with 5 MCP tools allowed. Gemini 4 Neon (\texttt{gemini-4-neon}) ran through Antigravity ACP, and DeepSeek V4 Pro (\texttt{deepseek/deepseek-v4-pro-0813}) and Qwen3-Coder-Next (\texttt{qwen/qwen3-coder-next}) ran through OpenRouter, all from 2026-12-09 to 12-10. Every editor used \texttt{high} reasoning effort except Qwen3-Coder-Next, which used the provider default. Agent sessions ran on our lab cluster, and Astra sessions also used cloud hosts. The Astra, Claude, and Gemini harnesses sent no sealed data.

\end{document}